\documentclass[10pt,twocolumn,letterpaper]{article}
\usepackage[pagenumbers]{cvpr}
\usepackage{multirow}
\usepackage{pifont}
\usepackage{colortbl}

\makeatletter
\renewcommand{\@maketitle}{\centering
  {\Large\bfseries\@title\par}
  \vskip 17pt
  {\large\begin{tabular}[t]{@{}c@{}}\@author\end{tabular}\par}
  \vskip 9pt
}
\makeatother

\newcommand{\okmark}{\textcolor{teal!80!black}{\ding{51}}}
\newcommand{\nomark}{\textcolor{gray!55}{\ding{55}}}
\newcommand{\nacell}{\textcolor{gray!45}{--}}
\newcommand{\mup}{$\uparrow$}

\definecolor{oursrow}{gray}{0.9}

\definecolor{cvprblue}{rgb}{0.21,0.49,0.74}
\usepackage[breaklinks,colorlinks,allcolors=cvprblue,urlcolor=black]{hyperref}

\title{InstructCD: A Unified Instruction-Following Framework\texorpdfstring{\\}{ }for Remote Sensing Change Detection}
\author{\href{https://openreview.net/profile?id=~Haoran_Wang43}{Haoran Wang}\textsuperscript{1,2,}\thanks{Haoran Wang and Xu Yang contributed equally as co-first authors.}\qquad
  \href{https://openreview.net/profile?id=~Xu_Yang39}{Xu Yang}\textsuperscript{1,2,*}\qquad
  \href{https://openreview.net/profile?id=~Jing_Yao2}{Jing Yao}\textsuperscript{1}\qquad
  \href{https://openreview.net/profile?id=~Yang_Zhang126}{Yang Zhang}\textsuperscript{3}\qquad
  \href{https://openreview.net/profile?id=~Zhengchao_Chen1}{Zhengchao Chen}\textsuperscript{1}\\[8pt]
  {\normalsize\textsuperscript{1}State Key Laboratory of Remote Sensing and Digital Earth,}\\
  {\normalsize Aerospace Information Research Institute, Chinese Academy of Sciences, Beijing 100101, China}\\
  {\normalsize\textsuperscript{2}University of Chinese Academy of Sciences, Beijing 100049, China}\\
  {\normalsize\textsuperscript{3}The Hong Kong University of Science and Technology (Guangzhou), Guangzhou 511453, China}\\[6pt]
  {\small\ttfamily \{wanghaoran23, yangxu252\}@mails.ucas.ac.cn, yaojing@aircas.ac.cn}\\
  {\small\ttfamily yzhang971@connect.hkust-gz.edu.cn, chenzc@radi.ac.cn}}
\hypersetup{
  pdftitle={\thetitle},
  pdfauthor={Haoran Wang, Xu Yang, Jing Yao, Yang Zhang, Zhengchao Chen}
}

\begin{document}

\maketitle

\begin{abstract}
Remote-sensing change detection has diverged into four paradigms: binary, semantic, referring, and reasoning, each addressed by specialized models and increasingly driven by natural-language instructions. Existing unified models cover only part of this spectrum, merging binary and semantic detection or coupling detection with question answering, yet none handles all four paradigms in one model. We present InstructCD, an instruction-following framework that recasts every paradigm as one interface and extends referring change detection to simultaneous multi-category queries. A language query produces a set of \texttt{<change>} tokens, and each token decodes to a mask, so the number and meaning of the outputs follow the instruction. A multimodal large language model generates the queries, a Temporal Scale Adapter encodes pre-change, post-change, and difference evidence, and a Flexible Mask Decoder outputs a variable number of masks. To evaluate these tasks, we build directional semantic queries, the multi-category referring set SECOND-Ref, and InstructCD-29K, a four-level reasoning benchmark whose supervision is recomputed deterministically from ground truth. Under a protocol where every baseline uses the same or a larger image encoder, InstructCD achieves the best primary metric on all four paradigms, and one jointly trained model rivals per-task specialists. Per-target evaluation and shuffled queries confirm each mask matches its category.
\end{abstract}

\section{Introduction}
\begin{figure}[t]
\centering
\includegraphics[width=\linewidth]{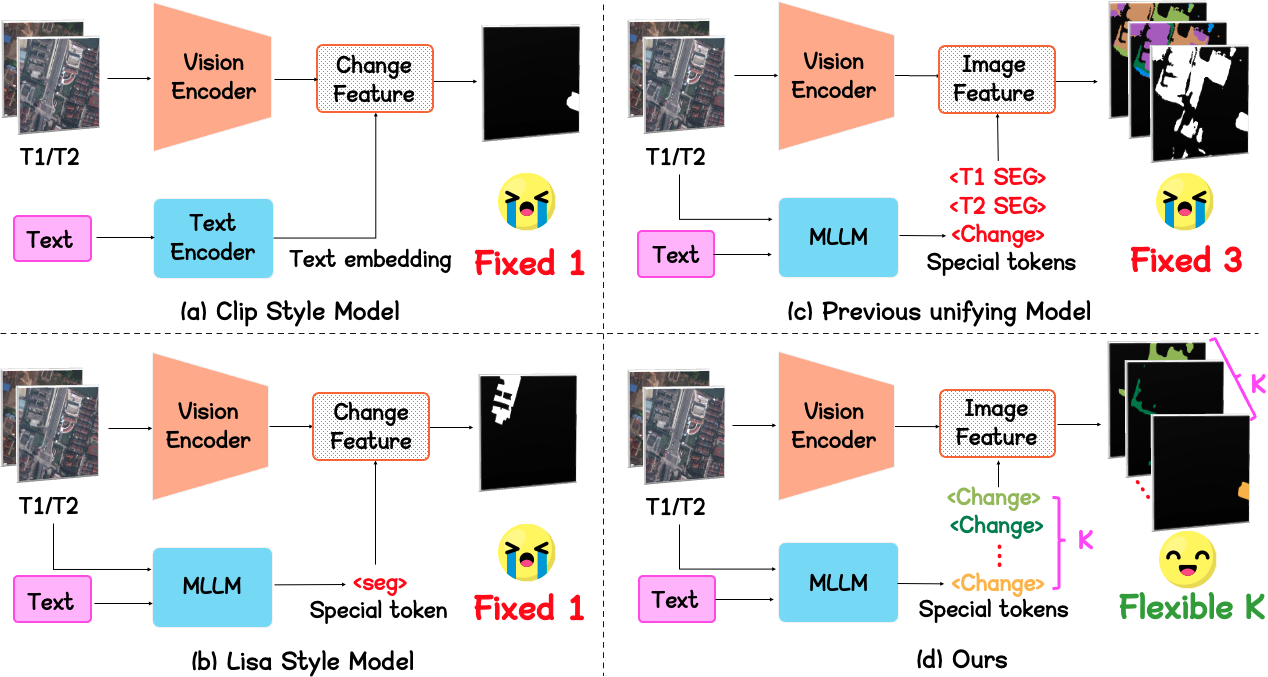}
\caption{Unlike CLIP-style (a), LISA-style (b), and prior unified models (c) restricted to fixed outputs, InstructCD (d) generates a flexible number $K$ of \texttt{<change>} queries from language instructions, unifying binary, semantic, category-referring, and reasoning change detection within one shared set of weights.}
\label{fig:teaser}
\end{figure}

Change detection compares co-registered remote-sensing images acquired at different times to localize how a scene has evolved. It supports urban expansion monitoring, disaster damage assessment, ecological surveying, and land-use enforcement, where the quantity of interest is the temporal transition rather than static scene content. Across these scenarios, practitioners require different levels of target specificity, ranging from coarse scene-wide alterations to fine-grained land-cover conversions and individual targets named by the user. Consequently, no single static change map can serve every operational need.

To meet these diverse demands, change detection has evolved from fixed-schema prediction to natural-language specification across four paradigms. Binary detection assigns all changed pixels to one foreground class~\citep{chen_spatial-temporal_2020,ji_fully_2019}, whereas semantic detection identifies directional land-cover transitions over a closed vocabulary~\citep{yang_semantic_2021}. Moving beyond closed schemas, referring change detection localizes explicitly named targets, while reasoning change detection resolves implicit descriptions of spatial relations, attributes, functional phenomena, or disaster causes. Grounding such instructions requires aligning language with bitemporal visual context to interpret relational or causal cues beyond single-date appearance or raw pixel differences alone.

Because these paradigms developed independently, existing systems train a separate model for each paradigm, while recent unified or language-driven methods cover only part of the spectrum. First, UniChange~\citep{zhang_unichange_2026} merges binary and semantic detection under a multimodal large language model (MLLM), yet remains a multi-task model whose prompts only trigger fixed-class [T1], [T2], and [CHANGE] tokens, supporting neither referring nor reasoning. Second, referring change detectors built on contrastive text encoders~\citep{dong_changeclip_2024,korkmaz_referring_2026} match explicit class names. Such encoders struggle with object relations, attribute binding, and spatial relations~\citep{kamath_text_2023} and encode the query without seeing either image, weak on spatial-attribute constraints and implicit functional or causal descriptions. When several classes are queried at once and each needs its own mask, single-mask decoders either merge the classes or require multiple passes, one per class. Third, MLLM-based ReasonCD~\citep{huang_reasoncd_2025} and Change-LISA~\citep{jia_change-lisa_2026} enable implicit reasoning yet output one segmentation token per query, failing to separate multi-category targets or the thirty directional semantic transitions. Finally, single-image multi-target models~\citep{ren_pixellm_2024,xia_gsva_2024} segment static appearance rather than directional bitemporal transitions, while GSVA~\citep{xia_gsva_2024} decides target presence in text via a rejection token before any mask decoding.

We therefore propose \textbf{InstructCD}, an instruction-following framework unifying all four paradigms by mapping a language query to a variable number of target-specific change masks (Figure~\ref{fig:teaser}). Instead of fixed heads or single-mask outputs, it uses an MLLM to jointly read both images and the instruction, stating each target before generating its \texttt{<change>} token. Conditioned on its preceding phrase and bitemporal context, each \texttt{<change>} query aligns its decoded mask with that target without post hoc matching. The four paradigms thus differ only by instruction. Binary detection produces one query for all changes, whereas semantic detection generates queries for thirty directional transitions. Referring detection supports simultaneous multi-category queries in one prompt, decoding per-class masks and empty masks for unchanged classes, while reasoning detection resolves implicit relational or causal descriptions into per-target queries.

\begin{figure*}[t!]
\centering
\includegraphics[width=\textwidth]{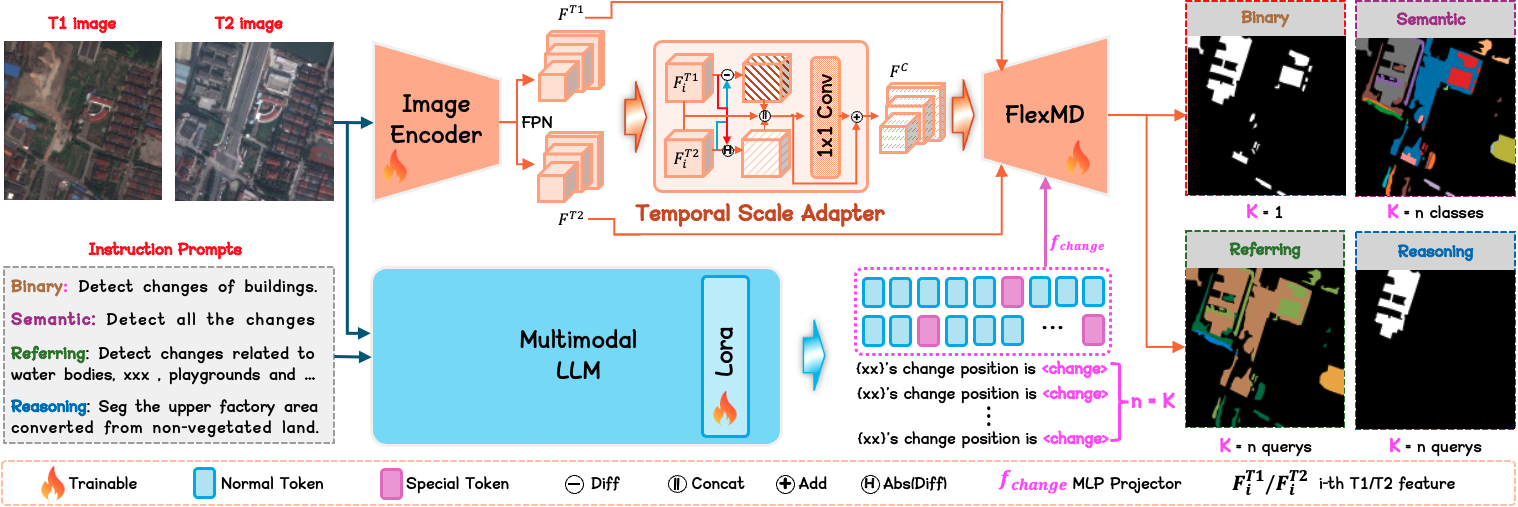}
\vspace{-12pt}
\caption{Overview of InstructCD. An image encoder and Temporal Scale Adapter extract pre-change, post-change, and difference features, an MLLM generates \texttt{<change>} tokens that $f_{\text{change}}$ projects into mask queries, and FlexMD decodes $K$ target masks.}
\label{fig:framework}
\vspace{-12pt}
\end{figure*}

In InstructCD (Figure~\ref{fig:framework}), an MLLM reads both images and the instruction, using compositional understanding and world knowledge~\citep{lai_lisa_2024} to encode multi-constraint or causal prompts into \texttt{<change>} queries. In parallel, an image encoder and Temporal Scale Adapter (TSA) extract multi-scale pre-change, post-change, and signed and absolute difference features to distinguish transition directions and highlight changed regions. A Flexible Mask Decoder (FlexMD) couples the queries and visual streams via query self-attention and bidirectional cross-attention, jointly decoding per-target masks and empty masks for absent targets. To evaluate multi-category referring and multi-level reasoning, we build SECOND-Ref and InstructCD-29K with supervision deterministically computed from annotations.

Our contributions are summarized as follows.
\begin{itemize}
\item \textbf{Unified interface and multi-category referring.} We unify binary, semantic, referring, and reasoning change detection through text-anchored \texttt{<change>} queries, extending referring detection to simultaneous multi-category queries and suppressing absent targets as empty masks without fixed heads or post hoc matching.

\item \textbf{Bitemporal multi-mask architecture.} We couple visually conditioned MLLM queries with a Temporal Scale Adapter and Flexible Mask Decoder, resolving relational or causal prompts over bitemporal evidence to decode a variable number of target-specific masks in one inference.

\item \textbf{New benchmarks and unified evaluation.} We build SECOND-Ref and the four-level InstructCD-29K with deterministic ground-truth supervision. Against baselines retrained with equal or larger image encoders, InstructCD leads all four paradigms, one jointly trained model rivals specialists, and per-target and shuffled-query tests confirm accurate mask-to-category alignment.
\end{itemize}

\section{Related Work}

\subsection{Specialized Change Detection}
Binary change detection has progressed from fully convolutional Siamese networks~\citep{caye_daudt_fully_2018} to attention~\citep{chen_spatial-temporal_2020} and Transformer architectures~\citep{chen_remote_2022,bandara_transformer-based_2022,fang_changer_2023}, alongside dense-connection~\citep{fang_snunet-cd_2022}, hierarchical-attention~\citep{han_hanet_2024}, state-space~\citep{chen_changemamba_2024}, and foundation-model designs~\citep{chen_time_2024}. Semantic change detection extends pixel-level localization to closed-set land-cover transitions~\citep{yang_semantic_2021}, with recent works adopting bitemporal interaction networks~\citep{ding_bi-temporal_2022,ding_joint_2024}, state-space models~\citep{chen_changemamba_2024}, and SAM-adapted backbones~\citep{mei_scd-sam_2024}. Although effective within their respective settings, these methods hardwire target definitions into fixed output heads and therefore cannot generalize across paradigms or follow user-specified instructions.

\subsection{Language-Driven and Unified Models}
Language has entered remote-sensing change detection via two routes. First, contrastive-encoder methods build on CLIP, with ChangeCLIP~\citep{dong_changeclip_2024} aligning bitemporal features to static prompts, RCDNet~\citep{korkmaz_referring_2026} conditioning single-category masks on CLIP embeddings, and VisTA~\citep{li_show_2024} classifying answers to templated change questions with one mask each. Lacking implicit reasoning, compositional parsing, and bitemporal visual context, they struggle with compositional or implicit queries and cannot separate multiple queried classes in one pass. Open-vocabulary methods~\citep{li_dynamicearth_2026,zhang_omniovcd_2026,kuang_memovcd_2026,guo_opendpr_2026} often compose foundation models without task-specific training, mostly returning one binary mask per name without evaluating spatial, attribute, or causal cues. Second, LLM-based methods include Change-Agent~\citep{liu_change-agent_2024}, which pairs fixed-class detection with captioning under an LLM agent, and MLLM segmentation models. UniChange~\citep{zhang_unichange_2026} merges binary and semantic detection via fixed-vocabulary [T1], [T2], and [CHANGE] tokens, supporting neither referring nor reasoning. ReasonCD~\citep{huang_reasoncd_2025} and Change-LISA~\citep{jia_change-lisa_2026} handle implicit reasoning yet output one mask per query, while Delta-LLaVA~\citep{li_decoding_2026} interleaves [SEG] tokens with change answers, evaluated only on semantic detection and question answering. By contrast, InstructCD unifies binary, semantic, multi-category referring, and multi-level reasoning change detection in one network.

\subsection{Reasoning and Referring Segmentation}
Single-image reasoning segmentation~\citep{lai_lisa_2024,yang_lisa_2023} introduced the embedding-as-mask paradigm, using special tokens from MLLMs~\citep{liu_visual_2023,bai_qwen25-vl_2025} to prompt segmentation backbones~\citep{kirillov_segment_2023,ravi_sam_2025}. PixelLM~\citep{ren_pixellm_2024} decodes multiple masks, GSVA~\citep{xia_gsva_2024} adds a rejection token for absent objects, and remote-sensing works address single-date reasoning~\citep{li_segearth-r1_2025} and multi-target extraction~\citep{xin_segearth-r2_2026}. However, unified change detection goes beyond static appearance, spanning binary and directional semantic detection, referring, and relational or causal reasoning across dates. Thus, InstructCD conditions text-anchored \texttt{<change>} queries on both images and bidirectionally couples them with pre-change, post-change, and difference features for joint decoding. Without a rejection token, it outputs one \texttt{<change>} token per target and empty masks for absent ones, preserving target-to-mask alignment across all four paradigms.

\section{Method}

\subsection{Unified Formulation}

We formulate every change-detection task as one instruction-following mapping. The inputs are a bitemporal image pair, the pre-change image $I_1$ and the post-change image $I_2$, together with a natural-language query $q$. Given the triplet $(I_1, I_2, q)$, InstructCD returns an ordered tuple of change masks of variable length
\begin{equation}
\label{eq:maskset}
\mathcal{M} = ( M_1, \dots, M_K ), \qquad M_k \in [0,1]^{H \times W},
\end{equation}
where $K$ is the number of changes named by $q$ rather than a constant fixed by the architecture.

One-to-one alignment links the generated text to the decoded masks. For each $k$, the $k$-th target phrase in the response, the $k$-th \texttt{<change>} token, the $k$-th query, and the $k$-th mask $M_k$ all denote the same change. The order of $\mathcal{M}$ thus follows the response without post hoc matching.

The four paradigms differ only in how the instruction sets $K$. Binary detection uses $K_{\mathrm{bin}}{=}1$, semantic detection $K_{\mathrm{sem}}{=}30$ over all ordered directions between $6$ classes, category referring $K_{\mathrm{ref}}{=}|\mathcal{C}_q|$ for the set $\mathcal{C}_q$ of queried categories, and reasoning $K_{\mathrm{rea}}{=}K_{\mathrm{desc}}$, the number of targets implied by the description. The rest of the model is identical across the four paradigms, and the supplementary material gives an example instruction, the mask meaning, and the absent-target behavior of each paradigm.

\subsection{Language-Side Query Generation}

The MLLM $\Phi$, instantiated as Qwen2.5-VL-7B~\citep{bai_qwen25-vl_2025} with LoRA, reads the bitemporal images $I_1, I_2$ and natural-language query $q$ to generate a length-$T$ response $(y_1, \dots, y_T) = \Phi(I_1, I_2, q)$ interleaving text with $K$ special \texttt{<change>} tokens, one per requested target. The response restates the $k$-th target followed by the $k$-th \texttt{<change>} token, as in ``trees change areas are \texttt{<change>}''. Because this template depends solely on $q$ rather than ground truth, both the count and positions of the tokens are query-determined, allowing us to feed the template and read all hidden states in one teacher-forced pass during training and evaluation. Across all per-task models in Table~\ref{tab:master}, free autoregressive generation reproduces this template and yields the same accuracy as teacher forcing, matching it word for word on every SECOND-Ref test query, while lowering only the semantic change detection scores by at most $0.18$ under joint training across all four paradigms.

\begin{figure}[t]
\centering
\includegraphics[width=\linewidth]{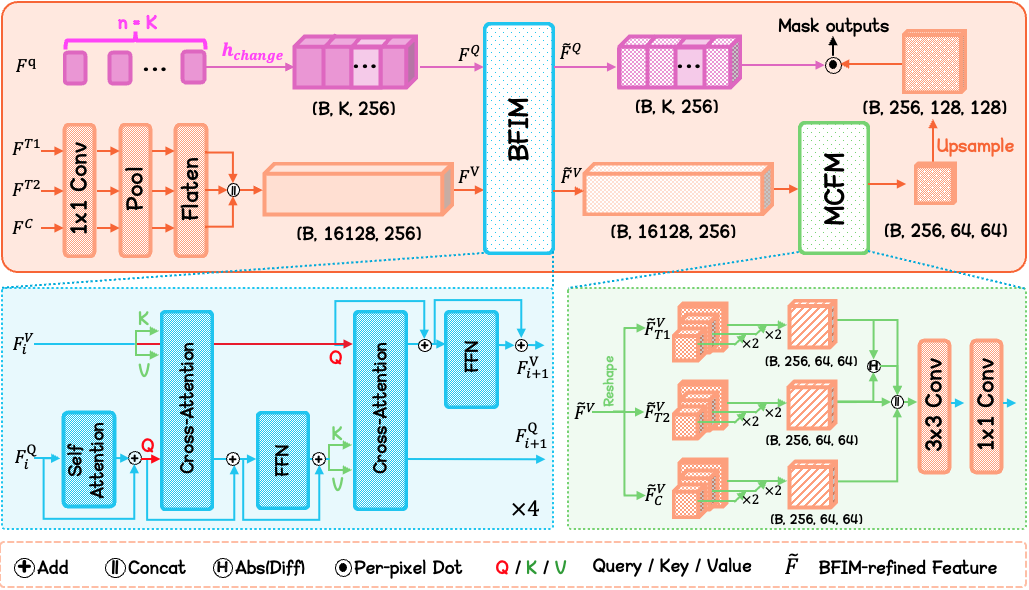}
\caption{The Flexible Mask Decoder (FlexMD). BFIM refines change queries and visual tokens. MCFM fuses pre-change, post-change, and difference features into one mask for each query.}
\label{fig:flexmd}
\end{figure}

Following \citet{lai_lisa_2024}, a two-layer MLP $f_{\text{change}}$ projects the hidden state $h_k \in \mathbb{R}^{3584}$ predicting the $k$-th \texttt{<change>} token to width $C{=}256$, forming
\begin{equation}
\label{eq:query-stack}
F^{Q} = \big[\, f_{\text{change}}(h_1);\, \dots;\, f_{\text{change}}(h_K) \,\big] \in \mathbb{R}^{K \times C},
\end{equation}
which we pass to FlexMD for mask decoding (Figure~\ref{fig:flexmd}).

\subsection{Temporal Scale Visual Encoding}

A shared-weight SAM2.1 Hiera-L encoder~\citep{ravi_sam_2025} reads the pre-change image $I_1$ and the post-change image $I_2$, and a feature pyramid unifies its stages to a common width $C{=}256$. After a high-resolution projection we keep three scales, of side $128$, $64$, and $32$, giving bitemporal features $F^{T1}$ and $F^{T2}$, each a triple of scale maps.

At each scale $s$, the Temporal Scale Adapter forms the temporal residual $\Delta_s = F^{T2}_s - F^{T1}_s$ and builds a change stream $F^{C}_s$ from the pre-change map, the post-change map, and the signed and absolute residuals, as in
\begin{equation}
\label{eq:change}
F^{C}_s = \mathrm{ConvRes}\!\left(\big[\, F^{T1}_s;\ F^{T2}_s;\ \Delta_s;\ |\Delta_s| \,\big]\right),
\end{equation}
where $[\,\cdot\,;\cdot\,]$ is channel concatenation, $|\cdot|$ is the element-wise absolute value, and $\mathrm{ConvRes}$ is a convolution followed by residual blocks. The signed residual keeps the direction of a change and the absolute residual keeps its magnitude. The decoder thus receives three aligned streams at every scale, $F^{T1}$, $F^{T2}$, and $F^{C}$, which carry the appearance of both dates and where and how strongly the scene has changed.

\subsection{Flexible Mask Decoder}
FlexMD first tokenizes the three visual streams. Each of $F^{T1}$, $F^{T2}$, and $F^{C}$ passes a $1{\times}1$ convolution, a pooling step, and a flatten, and the three are concatenated into a token bank $F^{V}\in\mathbb{R}^{B\times N\times C}$ of \mbox{$N{=}3{\times}(64^2{+}32^2{+}16^2){=}16128$} tokens, where $B$ is the batch size. The change queries form $F^{Q}\in\mathbb{R}^{B\times K\times C}$.

A Bidirectional Feature Interaction Module (BFIM) of four layers couples the two token sets. Let $F^{Q}_i$ and $F^{V}_i$ be the states at layer $i$, initialized as $F^{Q}_0{=}F^{Q}$ and $F^{V}_0{=}F^{V}$. Each layer updates the queries by self-attention and query-to-visual cross-attention and updates the visual tokens by visual-to-query cross-attention, and every attention is followed by a feed-forward network:
\begin{equation}
\label{eq:bfim}
\begin{aligned}
\hat{F}^{Q}_i &= F^{Q}_i + \mathrm{SA}(F^{Q}_i),\\
F^{Q}_{i+1} &= \mathrm{FFN}\!\big(\hat{F}^{Q}_i + \mathrm{CA}(\hat{F}^{Q}_i,\, F^{V}_i)\big),\\
F^{V}_{i+1} &= \mathrm{FFN}\!\big(F^{V}_i + \mathrm{CA}(F^{V}_i,\, F^{Q}_{i+1})\big),
\end{aligned}
\end{equation}
where $\mathrm{SA}$ is self-attention and $\mathrm{CA}(\mathrm{q},\mathrm{kv})$ is cross-attention whose first argument supplies the query. After four layers we obtain the refined sets $\tilde{F}^{Q}$ and $\tilde{F}^{V}$.

A Multi-scale Change Fusion Module (MCFM) turns $\tilde{F}^{V}$ into a dense feature. It reshapes $\tilde{F}^{V}$ back to the three streams, upsamples each stream top-down to $64\times64$ to give $\tilde{F}^{V}_{T1}$, $\tilde{F}^{V}_{T2}$, and $\tilde{F}^{V}_{C}$, and fuses them by
\begin{equation}
\label{eq:mcfm}
\begin{aligned}
G &= \big[\, \tilde{F}^{V}_{T1};\ \tilde{F}^{V}_{T2};\ |\tilde{F}^{V}_{T1}\!-\!\tilde{F}^{V}_{T2}|;\ \tilde{F}^{V}_{C} \,\big],\\
D &= \mathrm{Up}_2\big(\mathrm{Conv}_{1\times1}\,\mathrm{Conv}_{3\times3}\,G\big),
\end{aligned}
\end{equation}
where $G$ concatenates the four terms along the channel axis into $4C$ channels, the two convolutions reduce them to $C$ channels at $64\times64$, and $\mathrm{Up}_2$ upsamples by $2\times$, yielding a dense change feature $D\in\mathbb{R}^{B\times C\times128\times128}$ that integrates pre-change, post-change, and difference cues.

Each refined query decodes one mask via a per-pixel dot product with $D$, sigmoid $\sigma$, and upsampling $\mathrm{Up}$, as in
\begin{equation}
\label{eq:mask}
M_k = \mathrm{Up}\big(\sigma(\langle \tilde{F}^{Q}_k,\, D\rangle)\big),\qquad k=1,\dots,K,
\end{equation}
so computing $D$ once yields all $K$ masks at $512\times512$.

\subsection{Training}

We train InstructCD end-to-end with three equally weighted terms, $\mathcal{L} = \mathcal{L}_{\mathrm{CE}} + \mathcal{L}_{\mathrm{BCE}} + \mathcal{L}_{\mathrm{Dice}}$. Here $\mathcal{L}_{\mathrm{CE}}$ is the autoregressive cross-entropy loss on the textual response, guiding $\Phi$ to generate the target text and its $K$ \texttt{<change>} tokens, while $\mathcal{L}_{\mathrm{BCE}}$ and $\mathcal{L}_{\mathrm{Dice}}$ are per-mask binary cross-entropy and Dice losses against the ground-truth masks $M_k^{*}$.

We aggregate the mask terms hierarchically, averaging the $K$ mask losses within each sample before averaging over the batch, so a $K{=}30$ semantic sample does not outweigh a $K{=}1$ binary sample. Masks of absent targets are retained and supervised with an all-zero mask $M_k^{*}{=}\mathbf{0}$, with their loss weight warmed up from $0.05$ to $0.25$ to encourage empty mask predictions. Mask gradients backpropagate through the \texttt{<change>} queries into $\Phi$, training all components jointly with the image encoder unfrozen at a lower learning rate. One architecture of SAM2.1 Hiera-L, TSA, LoRA-adapted $\Phi$, and FlexMD serves all four paradigms.

\begin{table*}[t!]
\centering
\caption{Results under the unified protocol ($\times100$). Baselines use the SAM2.1 Hiera-L encoder of InstructCD except Change-LISA, which fine-tunes SAM ViT-H. Per-task trains one model per paradigm, and joint trains one model of the same size on all four. Per-task results are identical under teacher forcing (TF) and autoregressive decoding (AR). Reasoning scores average over L1 to L3 (Table~\ref{tab:levels}). \nacell~marks an unaddressed paradigm and \textit{Flex} a variable number of output masks. Best in bold and second underlined, excluding the joint rows.}
\label{tab:master}
{\scriptsize
\setlength{\tabcolsep}{2pt}
\renewcommand{\arraystretch}{1.05}
\begin{tabular*}{\textwidth}{@{\extracolsep{\fill}}l cc cccc cc cc c@{}}
\toprule
\multirow{3}{*}{Method}
& \multicolumn{2}{c}{Binary} & \multicolumn{4}{c}{Semantic} & \multicolumn{2}{c}{Referring} & \multicolumn{2}{c}{Reasoning} & \\
& \multicolumn{2}{c}{WHU-CD} & \multicolumn{4}{c}{SECOND} & \multicolumn{2}{c}{SECOND-Ref} & \multicolumn{2}{c}{InstructCD-29K} & \\
\cmidrule(lr){2-3}\cmidrule(lr){4-7}\cmidrule(lr){8-9}\cmidrule(lr){10-11}
& F1\,\mup & IoU\,\mup
& OA\,\mup & mIoU\,\mup & Fscd\,\mup & SeK\,\mup
& F1\,\mup & IoU\,\mup
& F1\,\mup & IoU\,\mup
& Flex \\
\midrule
\multicolumn{12}{l}{\textit{Binary-CD specialists}}\\
BIT & 85.67 & 74.93 & \nacell & \nacell & \nacell & \nacell & \nacell & \nacell & \nacell & \nacell & \nomark \\
ChangeFormer & 92.30 & 85.70 & \nacell & \nacell & \nacell & \nacell & \nacell & \nacell & \nacell & \nacell & \nomark \\
Changer & 86.09 & 75.57 & \nacell & \nacell & \nacell & \nacell & \nacell & \nacell & \nacell & \nacell & \nomark \\
TTP & 93.74 & 88.22 & \nacell & \nacell & \nacell & \nacell & \nacell & \nacell & \nacell & \nacell & \nomark \\
\midrule
\multicolumn{12}{l}{\textit{Semantic-CD specialists}}\\
SCanNet & \nacell & \nacell & 87.19 & 72.87 & \underline{63.28} & \underline{23.05} & \nacell & \nacell & \nacell & \nacell & \nomark \\
Bi-SRNet & \nacell & \nacell & 87.51 & \underline{73.13} & 62.67 & 22.73 & \nacell & \nacell & \nacell & \nacell & \nomark \\
MambaSCD & \nacell & \nacell & \underline{87.85} & 72.81 & 62.48 & 22.41 & \nacell & \nacell & \nacell & \nacell & \nomark \\
SCD-SAM & \nacell & \nacell & 85.68 & 71.23 & 60.84 & 20.79 & \nacell & \nacell & \nacell & \nacell & \nomark \\
\midrule
\multicolumn{12}{l}{\textit{Unified (partial)}}\\
UniChange & \underline{93.80} & \underline{88.32} & 87.83 & 72.27 & 63.07 & 22.28 & \nacell & \nacell & \nacell & \nacell & \nomark \\
\midrule
\multicolumn{12}{l}{\textit{Language-driven (referring + reasoning)}}\\
ChangeCLIP & \nacell & \nacell & \nacell & \nacell & \nacell & \nacell & 58.95 & 45.69 & 11.36 & 8.13 & \nomark \\
RCDNet & \nacell & \nacell & \nacell & \nacell & \nacell & \nacell & 61.48 & 48.55 & 39.65 & 31.94 & \nomark \\
Change-LISA & \nacell & \nacell & \nacell & \nacell & \nacell & \nacell & \underline{62.14} & \underline{48.86} & \underline{49.87} & \underline{39.01} & \nomark \\
\midrule
\rowcolor{oursrow}
\textbf{InstructCD (per-task)} & \textbf{94.18} & \textbf{89.00} & \textbf{87.99} & \textbf{73.16} & \textbf{64.09} & \textbf{23.59} & \textbf{63.79} & \textbf{50.57} & \textbf{52.67} & \textbf{40.74} & \okmark \\
\rowcolor{oursrow}
\textbf{InstructCD (joint, TF)} & 93.90 & 88.51 & 88.01 & 72.63 & 64.01 & 22.96 & 62.61 & 49.32 & 51.45 & 40.49 & \okmark \\
\rowcolor{oursrow}
\textbf{InstructCD (joint, AR)} & 93.90 & 88.51 & 87.98 & 72.53 & 63.87 & 22.78 & 62.61 & 49.32 & 51.45 & 40.49 & \okmark \\
\bottomrule
\end{tabular*}}
\vspace{-6pt}
\end{table*}

\section{Unified Tasks and Benchmarks}
\label{sec:bench}

\subsection{Binary and Semantic Change Detection}
For binary detection on WHU-CD with the Open-CD $512\times512$ tiles, each image pair forms one sample where a single \texttt{<change>} token targets the building-change mask.

On SECOND, we formulate semantic change detection as predicting $30$ directional transitions across its six land-cover classes, grouping pixels of each transition into one binary mask. Absent transitions receive all-zero masks, training the model to identify active ones while suppressing those that do not occur. At inference, we reconstruct the bitemporal semantic maps from these $30$ predictions. Pixels with all probabilities below $0.5$ are labeled unchanged on both dates, whereas each remaining pixel is assigned the pre- and post-change classes of its most probable transition.

\subsection{Category-Referring Change Detection}
For category-referring detection, a query specifies $K$ categories, and the model predicts one mask per category covering all transitions that start from or end in that class. For instance, when both $A\to B$ and $B\to C$ occur, querying $A$ and $C$ returns $A\to B$ pixels in the first mask and $B\to C$ pixels in the second. To build SECOND-Ref, we independently synthesize training and test queries from the official disjoint training and test splits of SECOND. On the training split, we enumerate candidate category combinations per image pair, including absent categories, and reweight them by class rarity to obtain $20{,}000$ training queries. On the held-out test split, we separately generate $1{,}694$ evaluation queries ($142$ all-negative) by sampling $K\in\{1,\dots,6\}$ categories across the test pairs. Construction details are provided in the supplementary material.

\subsection{Reasoning Change Detection: InstructCD-29K}
InstructCD-29K structures reasoning change detection into a four-level curriculum of $29{,}310$ samples built from SECOND~\citep{yang_semantic_2021} for land-cover transitions and xBD~\citep{gupta_xbd_2019} for post-disaster building damage. L1 queries direct class transitions, L2 adds attribute, spatial, and compositional constraints, L3 targets functional phenomena and disaster causality, and L0 includes adversarial negatives with empty masks. Rather than open-domain speculation, reasoning here resolves targets from relational, functional, and causal cues verifiable from the ground-truth annotations.

Two protocols keep annotations faithful and prevent data leakage. First, every supervised fact and target mask is deterministically computed from ground-truth labels, using GPT-5.5 solely to verbalize and paraphrase prompts. Each response matches the count of \texttt{<change>} tokens to its target masks for automated auditing, complemented by distractor design and human verification (see supplementary material). Second, splits are formed per source image pair before prompt generation into $23{,}450$ training, $2{,}930$ validation, and $2{,}930$ test samples, keeping all prompts and paraphrases of any pair within one split. In addition, all SECOND train and test samples across every paradigm strictly stay within the official splits, preventing cross-paradigm image leakage even under joint training.

We anchor SECOND-Ref and the land-cover part of InstructCD-29K on SECOND, as its pixel-level bitemporal labels span multiple cities~\citep{yang_semantic_2021} at $0.5$--$3$~m resolution~\citep{ding_bi-temporal_2022}. A $512\times 512$ tile thus covers $0.25$--$1.5$~km, where phrases like ``the largest patch in the lower left'' denote meaningful land-cover parcels. By contrast, Hi-UCD~\citep{tian_hi-ucd_2020} covers $30$~km$^2$ in one city at $0.1$~m (${\sim}50$~m per tile), and HRSCD~\citep{caye_daudt_multitask_2019} derives imprecise labels from land-use maps.

\section{Experiments and Results}
\subsection{Setup and Protocol}
\label{sec:setup}
We evaluate all methods under one protocol with identical splits, $512{\times}512$ inputs and ground truth, a $0.5$ threshold without test-time augmentation, and standardized mask outputs. Every baseline is retrained on our splits with the SAM2.1 Hiera-L encoder of InstructCD except Change-LISA, which fine-tunes its larger SAM ViT-H, so no baseline uses a smaller image encoder. Retrained scores may thus differ from published ones, e.g., UniChange obtains $88.32$ IoU on WHU-CD vs.\ $90.41$ originally. Unless noted otherwise, InstructCD denotes the per-task models.

All paradigms report changed-class IoU and F1. Semantic detection adds overall accuracy (OA), mIoU across the no-change and semantic classes, and Fscd on changed pixels, with separated kappa (SeK) as its primary metric. Reasoning averages IoU and F1 within each level and across all L1--L3 samples for the overall score. For multi-target referring or reasoning queries, predicted and ground-truth mask sets are each merged to compute union IoU, enabling fair comparison with single-mask methods. Since union IoU is invariant to swapping masks across categories, we also report per-target IoU for category referring. Each category in a query defines one target scored solely against its own ground-truth mask and averaged over all targets that undergo change, while queries with absent targets are evaluated in the supplementary material.

\begin{table}[htpb]
\centering
\caption{Category-referring IoU ($\times100$) versus the number $K$ of queried categories, under union IoU and per-target IoU (Section~\ref{sec:setup}). Best in bold within each block.}
\vspace{-6pt}
\label{tab:refk}
{\footnotesize
\setlength{\tabcolsep}{2pt}
\begin{tabular*}{\columnwidth}{@{\extracolsep{\fill}}lcccccc@{}}
\toprule
Model & $K{=}1$ & $K{=}2$ & $K{=}3$ & $K{=}4$ & $K{=}5$ & $K{=}6$ \\
\midrule
\multicolumn{7}{@{}l}{\textit{Union IoU}}\\
\textbf{InstructCD} & \textbf{41.57} & \textbf{48.01} & \textbf{49.83} & \textbf{52.57} & \textbf{53.62} & \textbf{54.15} \\
Change-LISA (union) & 40.92 & 45.58 & 48.77 & 50.55 & 51.97 & 52.09 \\
RCDNet & 40.56 & 43.99 & 46.77 & 51.58 & 52.14 & 52.44 \\
ChangeCLIP (union) & 35.78 & 41.30 & 44.68 & 48.56 & 49.91 & 49.73 \\
ChangeCLIP (single) & 35.85 & 39.85 & 43.13 & 46.66 & 48.00 & 48.24 \\
\midrule
\multicolumn{7}{@{}l}{\textit{Per-target IoU}}\\
\textbf{InstructCD} & \textbf{41.57} & \textbf{43.58} & \textbf{42.66} & \textbf{42.10} & \textbf{41.13} & \textbf{39.50} \\
RCDNet & 40.56 & 39.97 & 40.98 & 39.88 & 39.23 & 38.80 \\
ChangeCLIP (single) & 35.85 & 34.40 & 35.22 & 33.90 & 33.62 & 32.60 \\
\bottomrule
\end{tabular*}}
\vspace{-12pt}
\end{table}

\subsection{Binary and Semantic Change Detection}
\begin{figure*}[t]
\centering
\includegraphics[width=\textwidth]{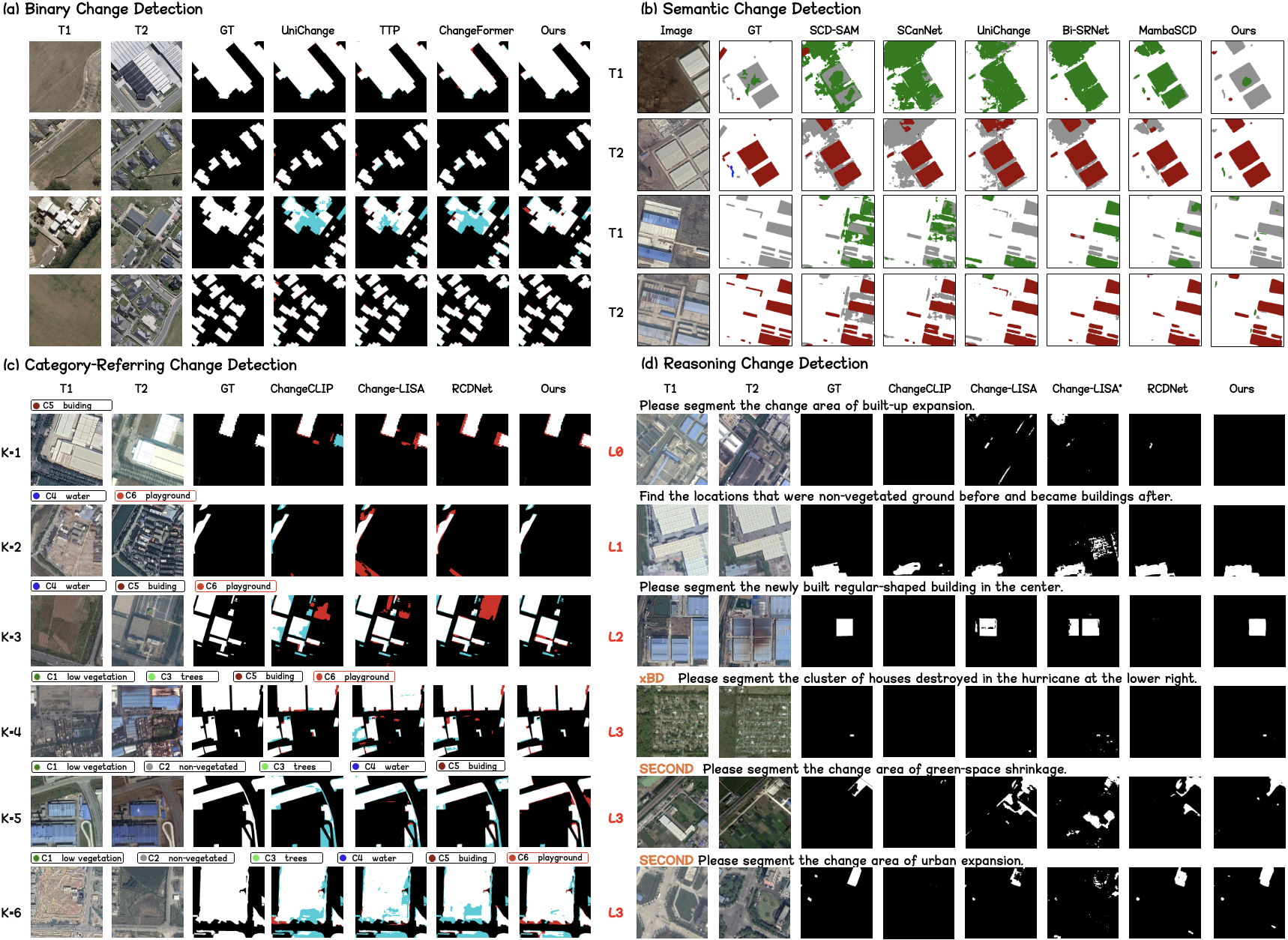}
\vspace{-14pt}
\caption{Qualitative results of the four paradigms. (a) Binary change detection on WHU-CD. (b) Semantic change detection on SECOND with pre-change (T1) and post-change (T2) maps. (c) Category-referring detection on SECOND-Ref for $K{=}1$--$6$, with queried classes above each row. (d) Reasoning detection on InstructCD-29K across L0--L3, with instructions above each row.}
\label{fig:qual}
\vspace{-10pt}
\end{figure*}

Table~\ref{tab:master} reports F1 and IoU on WHU-CD, with qualitative results in Figure~\ref{fig:qual}(a). InstructCD achieves $94.18$ F1 and $89.00$ IoU, surpassing the strongest baseline UniChange by $0.38$ F1 and $0.68$ IoU, as well as the top specialist TTP by $0.78$ IoU. A language-driven interface thus does not compromise accuracy on conventional binary detection.

On SECOND (Figure~\ref{fig:qual}(b)), InstructCD ranks first on every metric, leading SCanNet by $0.54$ SeK ($23.59$) and $0.81$ Fscd ($64.09$) and all specialists~\citep{ding_joint_2024,ding_bi-temporal_2022,chen_changemamba_2024,mei_scd-sam_2024} by at least $0.14$ OA and $0.03$ mIoU. Reading transition classes directly from text-anchored \texttt{<change>} queries thus outperforms dedicated multi-branch semantic heads.

\begin{table}[t]
\centering
\caption{Per-target referring results ($\times100$) over the $3{,}701$ changed targets of SECOND-Ref. Best in bold.}
\label{tab:perslot}
{\footnotesize
\setlength{\tabcolsep}{3pt}
\begin{tabular*}{\columnwidth}{@{\extracolsep{\fill}}lcccc@{}}
\toprule
Method & IoU & F1 & Precision & Recall \\
\midrule
ChangeCLIP & 33.79 & 44.09 & \textbf{61.12} & 40.04 \\
RCDNet & 39.61 & 50.37 & 60.57 & 48.71 \\
InstructCD & \textbf{41.33} & \textbf{52.65} & 59.93 & \textbf{52.93} \\
\bottomrule
\end{tabular*}}
\end{table}

\subsection{Category-Referring Change Detection}
Table~\ref{tab:master} reports overall SECOND-Ref results under union IoU, Table~\ref{tab:refk} breaks them down by the number of queried categories $K$, and Figure~\ref{fig:qual}(c) shows qualitative examples. To evaluate single-mask baselines on $K$-category queries, the \textit{union} setting places all $K$ categories in one prompt and scores the returned mask, whereas the \textit{single} setting queries each category in a separate pass and merges the $K$ masks. Change-LISA and ChangeCLIP adopt the union setting in \mbox{Table~\ref{tab:master}} (and single-setting ChangeCLIP also in \mbox{Table~\ref{tab:refk}}), while RCDNet accepts one category per prompt and always uses the single setting. Under union evaluation, InstructCD leads in overall F1 ($63.79$), IoU ($50.57$), and across every $K\in\{1,\dots,6\}$, outperforming the strongest baseline by $0.65$ IoU at $K{=}1$ and $0.99$--$2.43$ IoU for $K{\ge}2$.

Beyond merged masks, per-target IoU (Section~\ref{sec:setup}) checks whether each mask localizes its own category. As this metric requires per-category predictions, we compare InstructCD with RCDNet and single-setting ChangeCLIP, both running $K$ separate passes per query. Over the $3{,}701$ changed targets (Table~\ref{tab:perslot}), InstructCD achieves $41.33$ IoU versus $39.61$ for RCDNet and $33.79$ for ChangeCLIP, keeping comparable precision while substantially improving recall ($52.93$ vs.\ $48.71$ and $40.04$). Regardless of $K$ ($K{=}1$--$6$), InstructCD consistently ranks first in both union IoU and per-target IoU (Table~\ref{tab:refk}), surpassing RCDNet by $0.70$--$3.61$ per-target IoU and leading on five of six classes (supplementary material) with one inference per query.

To verify that masks track category semantics rather than prompt position, Table~\ref{tab:shuffle} shuffles the category order of all $1{,}420$ queries with $K{\ge}2$. This changes per-target IoU by at most $0.05$ under both teacher-forced and autoregressive decoding. In autoregressive mode, the model follows the shuffled order in $1{,}419$ queries ($99.93\%$) and outputs the exact queried category set in all $1{,}420$ cases.

Finally, querying more categories at once incurs a small accuracy loss. On the $275$ test pairs queried with all six categories, evaluating all $63$ category combinations and averaging by subset size lowers per-target IoU from $41.36$ at $K{=}1$ to $39.50$ at $K{=}6$. The drop is mainly in tree ($-4.85$) and low vegetation ($-2.18$), whereas building and water vary by under $0.5$. On the same targets, InstructCD still surpasses RCDNet at every $K$, leading by $2.56$ IoU at $K{=}1$ and $0.70$ at $K{=}6$ (supplementary material).

\begin{table}[t]
\centering
\caption{Shuffling the category order of the $1{,}420$ queries with $K{\ge}2$ ($\times100$). Order and Set are the shares of autoregressive responses that follow the query order and that name exactly the queried categories.}
\label{tab:shuffle}
{\footnotesize
\setlength{\tabcolsep}{3pt}
\begin{tabular*}{\columnwidth}{@{\extracolsep{\fill}}llcccc@{}}
\toprule
Decoding & Query order & IoU & F1 & Order & Set \\
\midrule
\multirow{2}{*}{TF} & original & 41.33 & 52.65 & \nacell & \nacell \\
 & shuffled & 41.28 & 52.60 & \nacell & \nacell \\
\midrule
\multirow{2}{*}{AR} & original & 41.33 & 52.65 & 100.00 & 100.00 \\
 & shuffled & 41.29 & 52.60 & 99.93 & 100.00 \\
\bottomrule
\end{tabular*}}
\end{table}

\begin{table*}[t]
\centering
\caption{Ablations ($\times100$). The upper block scales the SAM2.1 Hiera encoder, and the lower block replaces modules. Best in bold.}
\label{tab:ablation}
{\small
\setlength{\tabcolsep}{4pt}
\renewcommand{\arraystretch}{1.0}
\begin{tabular*}{\textwidth}{@{\extracolsep{\fill}}l cc cc c cc@{}}
\toprule
\multirow{2}{*}{Config.}
& \multicolumn{2}{c}{Binary} & \multicolumn{2}{c}{Semantic} & Ref. & \multicolumn{2}{c}{Reason.} \\
\cmidrule(lr){2-3}\cmidrule(lr){4-5}\cmidrule(lr){6-6}\cmidrule(lr){7-8}
& F1 & IoU & SeK & mIoU & IoU & F1 & IoU \\
\midrule
\multicolumn{8}{@{}l}{\textit{Backbone scale (SAM2.1 Hiera)}}\\
Hiera-T  & 91.94 & 85.09 & 21.85 & 72.34 & 48.49 & 51.76 & 39.74 \\
Hiera-S  & 92.09 & 85.34 & 22.40 & 72.38 & 48.17 & 52.13 & 40.13 \\
Hiera-B+ & 92.22 & 85.57 & 22.66 & 72.35 & 49.47 & 52.04 & 39.94 \\
Hiera-L  & 94.18 & 89.00 & 23.59 & 73.16 & 50.57 & 52.67 & 40.74 \\
\midrule
\multicolumn{8}{@{}l}{\textit{Module ablation (main line)}}\\
Full            & \textbf{94.18} & \textbf{89.00} & \textbf{23.59} & 73.16 & \textbf{50.57} & \textbf{52.67} & \textbf{40.74} \\
$-$TSA          & 93.31 & 87.46 & 23.54 & \textbf{73.40} & 49.48 & 52.09 & 40.32 \\
$-$FlexMD       & 93.46 & 87.73 & 22.83 & 72.68 & 49.19 & 47.51 & 35.79 \\
$-$TSA$-$FlexMD & 93.50 & 87.79 & 22.79 & 72.83 & 49.43 & 48.50 & 36.41 \\
\bottomrule
\end{tabular*}}
\vspace{-6pt}
\end{table*}

\subsection{Reasoning Change Detection}
Table~\ref{tab:master} reports overall results on InstructCD-29K, Table~\ref{tab:levels} breaks them down across L1--L3, and Figure~\ref{fig:qual}(d) shows qualitative examples. Despite Change-LISA using a larger SAM ViT-H encoder, InstructCD leads overall with $40.74$ IoU and $52.67$ F1, ahead of Change-LISA at $39.01$ and $49.87$. Across difficulty levels, InstructCD ranks first on direct L1 transitions at $44.87$ IoU and achieves a $6.12$ IoU margin over Change-LISA on compositional L2 queries, reaching $37.06$ against $30.94$, where localizing targets requires jointly resolving attributes, spatial relations, and ordinal cues across both dates. On L3 queries involving functional phenomena and disaster causality, InstructCD trails ViT-H-based Change-LISA by $1.54$ IoU while outperforming CLIP-based RCDNet by $8.09$ IoU.

Table~\ref{tab:levels} further disentangles the roles of visually conditioned query encoding and bitemporal mask decoding. First, a contrastive encoder can suffice when class names are explicit on L1, where CLIP-based RCDNet reaches $44.74$ IoU and nearly matches InstructCD. However, lacking compositional syntax parsing, implicit reasoning, and bitemporal visual perception during query encoding~\citep{kamath_text_2023}, ChangeCLIP collapses to $0.02$ IoU on L2 and RCDNet drops to $16.79$ on L2 and $30.57$ on L3. Conversely, $-$TSA$-$FlexMD, which retains our MLLM to read both images with the prompt while using simple feature differencing and a plain FPN decoder, reaches $31.47$ IoU on L2 and $33.97$ on L3, sitting $2.96$ IoU below RCDNet on L1 yet $14.68$ and $3.40$ above it on L2 and L3. The gap on relational and causal instructions therefore points first to the query encoder rather than the decoder. Second, MLLM queries alone do not explain our L2 lead over other MLLM detectors. Using a plain FPN in $-$FlexMD drops L2 IoU from $37.06$ to $30.92$, nearly matching the MLLM-based Change-LISA at $30.94$, and lowers L3 by $4.73$ IoU. FlexMD, which couples \texttt{<change>} queries with pre-change, post-change, and difference streams, is thus crucial for fine-grained spatial and relational disambiguation.

\begin{table}[t]
\centering
\caption{Reasoning IoU ($\times100$) by level, with $999$, $791$, and $590$ test samples in L1, L2, and L3. The lower block replaces modules as in Table~\ref{tab:ablation}. Best in bold and second underlined, excluding the lower block.}
\label{tab:levels}
{\footnotesize
\setlength{\tabcolsep}{2pt}
\begin{tabular*}{\columnwidth}{@{\extracolsep{\fill}}lcccc@{}}
\toprule
Method & L1\,\mup & L2\,\mup & L3\,\mup & Overall\,\mup \\
\midrule
ChangeCLIP & 11.44 & 0.02 & 13.40 & 8.13 \\
RCDNet & \underline{44.74} & 16.79 & 30.57 & 31.94 \\
Change-LISA & 44.68 & \underline{30.94} & \textbf{40.20} & \underline{39.01} \\
\midrule
\rowcolor{oursrow}
\textbf{InstructCD} & \textbf{44.87} & \textbf{37.06} & \underline{38.66} & \textbf{40.74} \\
\midrule
$-$TSA & 44.40 & 37.22 & 37.55 & 40.32 \\
$-$FlexMD & 40.75 & 30.92 & 33.93 & 35.79 \\
$-$TSA$-$FlexMD & 41.78 & 31.47 & 33.97 & 36.41 \\
\bottomrule
\end{tabular*}}
\end{table}

\subsection{Joint Training and Ablations}
The joint rows in Table~\ref{tab:master} evaluate one model trained across all four paradigms. Under teacher forcing, it stays within $1.25$ points of the per-task models across all binary, semantic, referring, and overall reasoning metrics, improving on L1 and L3 while trailing on L2 (supplementary material). Autoregressive decoding alters only semantic scores, lowering them by at most $0.18$. In Table~\ref{tab:ablation}, ablations replace rather than drop modules, using per-scale absolute differences in $-$TSA and a plain FPN decoder in $-$FlexMD. Removing FlexMD degrades semantic, referring, and reasoning more than removing TSA, especially on reasoning, where overall IoU falls from $40.74$ to $35.79$.

Scaling the encoder from Hiera-T to Hiera-L improves every paradigm, yet backbone scale alone does not explain our margins in Table~\ref{tab:master}. Keeping Hiera-L and the MLLM, $-$TSA$-$FlexMD trails the top baseline on every binary, semantic, and reasoning metric, while removing TSA degrades six of seven metrics, except semantic mIoU.

\subsection{Failure Cases and Cost}
Three failure modes recur. Rare transitions show high variance in per-transition tail analysis (supplementary material). Confusable tree and low vegetation are the weakest referring classes at $18.67$ and $30.94$ per-target IoU vs.\ $60.23$ for building, degrading clearly when co-queried. Compositional L2 remains the hardest reasoning level at $37.06$ IoU. For cost, one teacher-forced pass takes $231$~ms and $19.9$~GiB per $512{\times}512$ pair on an H100 GPU, and shared decoding adds only $0.32\%$ latency from $1$ to $6$ masks.

\section{Conclusion}
We presented InstructCD, which unifies binary, semantic, referring, and reasoning change detection by decoding text-anchored \texttt{<change>} tokens in MLLM responses into target masks. It achieves top primary metrics across all four paradigms, one joint model rivals per-task specialists, and per-target and shuffled evaluations verify faithful category-mask alignment. Still, our benchmarks focus on the six SECOND classes and xBD building damage, with slight drops on co-queried confusable classes. InstructCD also assumes co-registered image pairs, is sensitive to off-nadir views, and incurs higher compute than specialist models.

\section*{LLM Usage Statement}
We used Claude Opus 5.5 to polish the language of the manuscript text, including grammar and wording, throughout all sections. All technical content, numbers, and claims were written by the authors, and the authors reviewed every AI-assisted edit. GPT-5.5 synthesizes and paraphrases the referring expressions of our benchmarks as part of their construction, described in Section~\ref{sec:bench} and the supplementary material, after all supervised facts are computed from the annotations. We did not use generative AI tools for research ideation, method design, experiments, or data analysis. We take full responsibility for the content of this work.


{
    \small
    \begin{thebibliography}{40}
\providecommand{\natexlab}[1]{#1}
\providecommand{\url}[1]{\texttt{#1}}
\expandafter\ifx\csname urlstyle\endcsname\relax
  \providecommand{\doi}[1]{doi: #1}\else
  \providecommand{\doi}{doi: \begingroup \urlstyle{rm}\Url}\fi

\bibitem[Bai et~al.(2025)Bai, Chen, Liu, Wang, Ge, Song, Dang, Wang, Wang,
  Tang, Zhong, Zhu, Yang, Li, Wan, Wang, Ding, Fu, Xu, Ye, Zhang, Xie, Cheng,
  Zhang, Yang, Xu, and Lin]{bai_qwen25-vl_2025}
Shuai Bai, Keqin Chen, Xuejing Liu, Jialin Wang, Wenbin Ge, Sibo Song, Kai
  Dang, Peng Wang, Shijie Wang, Jun Tang, Humen Zhong, Yuanzhi Zhu, Mingkun
  Yang, Zhaohai Li, Jianqiang Wan, Pengfei Wang, Wei Ding, Zheren Fu, Yiheng
  Xu, Jiabo Ye, Xi Zhang, Tianbao Xie, Zesen Cheng, Hang Zhang, Zhibo Yang,
  Haiyang Xu, and Junyang Lin.
\newblock Qwen2.5-{VL} {Technical} {Report}, 2025.

\bibitem[Bandara and Patel(2022)]{bandara_transformer-based_2022}
Wele Gedara~Chaminda Bandara and Vishal~M. Patel.
\newblock A {Transformer}-{Based} {Siamese} {Network} for {Change} {Detection}.
\newblock In \emph{IGARSS 2022 - 2022 IEEE International Geoscience and Remote
  Sensing Symposium}, pages 207--210, 2022.

\bibitem[Caye~Daudt et~al.(2018)Caye~Daudt, Le~Saux, and
  Boulch]{caye_daudt_fully_2018}
Rodrigo Caye~Daudt, Bertrand Le~Saux, and Alexandre Boulch.
\newblock Fully {Convolutional} {Siamese} {Networks} for {Change} {Detection}.
\newblock In \emph{2018 25th {IEEE} {International} {Conference} on {Image}
  {Processing} ({ICIP})}, pages 4063--4067, Athens, 2018. IEEE.

\bibitem[Caye~Daudt et~al.(2019)Caye~Daudt, Le~Saux, Boulch, and
  Gousseau]{caye_daudt_multitask_2019}
Rodrigo Caye~Daudt, Bertrand Le~Saux, Alexandre Boulch, and Yann Gousseau.
\newblock Multitask learning for large-scale semantic change detection.
\newblock \emph{Computer Vision and Image Understanding}, 187:\penalty0 102783,
  2019.

\bibitem[Chen and Shi(2020)]{chen_spatial-temporal_2020}
Hao Chen and Zhenwei Shi.
\newblock A {Spatial}-{Temporal} {Attention}-{Based} {Method} and a {New}
  {Dataset} for {Remote} {Sensing} {Image} {Change} {Detection}.
\newblock \emph{Remote Sensing}, 12\penalty0 (10):\penalty0 1662, 2020.

\bibitem[Chen et~al.(2022)Chen, Qi, and Shi]{chen_remote_2022}
Hao Chen, Zipeng Qi, and Zhenwei Shi.
\newblock Remote {Sensing} {Image} {Change} {Detection} {With} {Transformers}.
\newblock \emph{IEEE Transactions on Geoscience and Remote Sensing},
  60:\penalty0 1--14, 2022.

\bibitem[Chen et~al.(2024{\natexlab{a}})Chen, Song, Han, Xia, and
  Yokoya]{chen_changemamba_2024}
Hongruixuan Chen, Jian Song, Chengxi Han, Junshi Xia, and Naoto Yokoya.
\newblock {ChangeMamba}: {Remote} {Sensing} {Change} {Detection} {With}
  {Spatiotemporal} {State} {Space} {Model}.
\newblock \emph{IEEE Transactions on Geoscience and Remote Sensing},
  62:\penalty0 1--20, 2024{\natexlab{a}}.

\bibitem[Chen et~al.(2024{\natexlab{b}})Chen, Liu, Li, Liu, Chen, Zhang, Zou,
  and Shi]{chen_time_2024}
Keyan Chen, Chengyang Liu, Wenyuan Li, Zili Liu, Hao Chen, Haotian Zhang,
  Zhengxia Zou, and Zhenwei Shi.
\newblock Time {Travelling} {Pixels}: {Bitemporal} {Features} {Integration}
  with {Foundation} {Model} for {Remote} {Sensing} {Image} {Change}
  {Detection}.
\newblock In \emph{IGARSS 2024 - 2024 IEEE International Geoscience and Remote
  Sensing Symposium}, pages 8581--8584, 2024{\natexlab{b}}.

\bibitem[Ding et~al.(2022)Ding, Guo, Liu, Mou, Zhang, and
  Bruzzone]{ding_bi-temporal_2022}
Lei Ding, Haitao Guo, Sicong Liu, Lichao Mou, Jing Zhang, and Lorenzo Bruzzone.
\newblock Bi-{Temporal} {Semantic} {Reasoning} for the {Semantic} {Change}
  {Detection} in {HR} {Remote} {Sensing} {Images}.
\newblock \emph{IEEE Transactions on Geoscience and Remote Sensing},
  60:\penalty0 1--14, 2022.

\bibitem[Ding et~al.(2024)Ding, Zhang, Guo, Zhang, Liu, and
  Bruzzone]{ding_joint_2024}
Lei Ding, Jing Zhang, Haitao Guo, Kai Zhang, Bing Liu, and Lorenzo Bruzzone.
\newblock Joint {Spatio}-{Temporal} {Modeling} for {Semantic} {Change}
  {Detection} in {Remote} {Sensing} {Images}.
\newblock \emph{IEEE Transactions on Geoscience and Remote Sensing},
  62:\penalty0 1--14, 2024.

\bibitem[Dong et~al.(2024)Dong, Wang, Du, and Meng]{dong_changeclip_2024}
Sijun Dong, Libo Wang, Bo Du, and Xiaoliang Meng.
\newblock {ChangeCLIP}: {Remote} sensing change detection with multimodal
  vision-language representation learning.
\newblock \emph{ISPRS Journal of Photogrammetry and Remote Sensing},
  208:\penalty0 53--69, 2024.

\bibitem[Fang et~al.(2022)Fang, Li, Shao, and Li]{fang_snunet-cd_2022}
Sheng Fang, Kaiyu Li, Jinyuan Shao, and Zhe Li.
\newblock {SNUNet}-{CD}: {A} {Densely} {Connected} {Siamese} {Network} for
  {Change} {Detection} of {VHR} {Images}.
\newblock \emph{IEEE Geoscience and Remote Sensing Letters}, 19:\penalty0 1--5,
  2022.

\bibitem[Fang et~al.(2023)Fang, Li, and Li]{fang_changer_2023}
Sheng Fang, Kaiyu Li, and Zhe Li.
\newblock Changer: {Feature} {Interaction} is {What} {You} {Need} for {Change}
  {Detection}.
\newblock \emph{IEEE Transactions on Geoscience and Remote Sensing},
  61:\penalty0 1--11, 2023.

\bibitem[Guo et~al.(2026)Guo, Wang, Liu, and Zhong]{guo_opendpr_2026}
Qi Guo, Jue Wang, Yinhe Liu, and Yanfei Zhong.
\newblock {OpenDPR}: {Open}-{Vocabulary} {Change} {Detection} via
  {Vision}-{Centric} {Diffusion}-{Guided} {Prototype} {Retrieval} for {Remote}
  {Sensing} {Imagery}.
\newblock In \emph{Proceedings of the IEEE/CVF Conference on Computer Vision
  and Pattern Recognition (CVPR)}, pages 20399--20409, 2026.

\bibitem[Gupta et~al.(2019)Gupta, Goodman, Patel, Hosfelt, Sajeev, Heim, Doshi,
  Lucas, Choset, and Gaston]{gupta_xbd_2019}
Ritwik Gupta, Bryce Goodman, Nirav Patel, Ricky Hosfelt, Sandra Sajeev, Eric
  Heim, Jigar Doshi, Keane Lucas, Howie Choset, and Matthew Gaston.
\newblock Creating {xBD}: {A} {Dataset} for {Assessing} {Building} {Damage}
  from {Satellite} {Imagery}.
\newblock In \emph{Proceedings of the IEEE/CVF Conference on Computer Vision
  and Pattern Recognition Workshops (CVPRW)}, pages 10--17, 2019.

\bibitem[Han et~al.(2023)Han, Wu, Guo, Hu, and Chen]{han_hanet_2024}
Chengxi Han, Chen Wu, Haonan Guo, Meiqi Hu, and Hongruixuan Chen.
\newblock {HANet}: {A} {Hierarchical} {Attention} {Network} for {Change}
  {Detection} {With} {Bitemporal} {Very}-{High}-{Resolution} {Remote} {Sensing}
  {Images}.
\newblock \emph{IEEE Journal of Selected Topics in Applied Earth Observations
  and Remote Sensing}, 16:\penalty0 3867--3878, 2023.

\bibitem[Huang et~al.(2025)Huang, Yu, Zhang, Wang, and
  Ruan]{huang_reasoncd_2025}
Zhenyang Huang, Xiao Yu, Yi Zhang, Decheng Wang, and Hang Ruan.
\newblock {ReasonCD}: {A} {Multimodal} {Reasoning} {Large} {Model} for
  {Implicit} {Change}-of-{Interest} {Semantic} {Mining}, 2025.

\bibitem[Ji et~al.(2019)Ji, Wei, and Lu]{ji_fully_2019}
Shunping Ji, Shiqing Wei, and Meng Lu.
\newblock Fully {Convolutional} {Networks} for {Multisource} {Building}
  {Extraction} {From} an {Open} {Aerial} and {Satellite} {Imagery} {Data}
  {Set}.
\newblock \emph{IEEE Transactions on Geoscience and Remote Sensing},
  57\penalty0 (1):\penalty0 574--586, 2019.

\bibitem[Jia et~al.(2026)Jia, Chen, Zhang, and Xue]{jia_change-lisa_2026}
Xiangyu Jia, Zhibo Chen, Shengyi Zhang, and Xiaojing Xue.
\newblock Change-{LISA}: {Language}-{Guided} {Reasoning} for {Remote} {Sensing}
  {Change} {Detection}.
\newblock \emph{IEEE Transactions on Geoscience and Remote Sensing},
  64:\penalty0 1--15, 2026.

\bibitem[Kamath et~al.(2023)Kamath, Hessel, and Chang]{kamath_text_2023}
Amita Kamath, Jack Hessel, and Kai-Wei Chang.
\newblock Text encoders bottleneck compositionality in contrastive
  vision-language models.
\newblock In \emph{Proceedings of the 2023 Conference on Empirical Methods in
  Natural Language Processing}, pages 4933--4944, 2023.

\bibitem[Kirillov et~al.(2023)Kirillov, Mintun, Ravi, Mao, Rolland, Gustafson,
  Xiao, Whitehead, Berg, Lo, Dollár, and Girshick]{kirillov_segment_2023}
Alexander Kirillov, Eric Mintun, Nikhila Ravi, Hanzi Mao, Chloe Rolland, Laura
  Gustafson, Tete Xiao, Spencer Whitehead, Alexander~C. Berg, Wan-Yen Lo, Piotr
  Dollár, and Ross Girshick.
\newblock Segment {Anything}.
\newblock In \emph{2023 {IEEE}/{CVF} {International} {Conference} on {Computer}
  {Vision} ({ICCV})}, pages 3992--4003, Paris, France, 2023. IEEE.

\bibitem[Korkmaz et~al.(2026)Korkmaz, Paranjape, de~Melo, and
  Patel]{korkmaz_referring_2026}
Yilmaz Korkmaz, Jay~N. Paranjape, Celso~M. de Melo, and Vishal~M. Patel.
\newblock Referring {Change} {Detection} in {Remote} {Sensing} {Imagery}.
\newblock In \emph{2026 IEEE/CVF Winter Conference on Applications of Computer
  Vision (WACV)}, pages 106--116, 2026.

\bibitem[Kuang et~al.(2026)Kuang, Chang, Liang, Wang, He, Li, and
  Bi]{kuang_memovcd_2026}
Zuzheng Kuang, Honghao Chang, Boqiang Liang, Haoqian Wang, Lijun He, Fan Li,
  and Haixia Bi.
\newblock {MemOVCD}: {Training}-{Free} {Open}-{Vocabulary} {Change} {Detection}
  via {Cross}-{Temporal} {Memory} {Reasoning} and {Global}-{Local} {Adaptive}
  {Rectification}, 2026.

\bibitem[Lai et~al.(2024)Lai, Tian, Chen, Li, Yuan, Liu, and
  Jia]{lai_lisa_2024}
Xin Lai, Zhuotao Tian, Yukang Chen, Yanwei Li, Yuhui Yuan, Shu Liu, and Jiaya
  Jia.
\newblock {LISA}: {Reasoning} {Segmentation} via {Large} {Language} {Model}.
\newblock In \emph{2024 {IEEE}/{CVF} {Conference} on {Computer} {Vision} and
  {Pattern} {Recognition} ({CVPR})}, pages 9579--9589, Seattle, WA, USA, 2024.
  IEEE.

\bibitem[Li et~al.(2024)Li, Dong, Wang, Li, Wang, Gao, and Chua]{li_show_2024}
Ke Li, Fuyu Dong, Di Wang, Shaofeng Li, Quan Wang, Xinbo Gao, and Tat-Seng
  Chua.
\newblock Show {Me} {What} and {Where} has {Changed}? {Question} {Answering}
  and {Grounding} for {Remote} {Sensing} {Change} {Detection}, 2024.

\bibitem[Li et~al.(2025)Li, Xin, Pang, Pang, Deng, Yao, Xia, Meng, Wang, and
  Cao]{li_segearth-r1_2025}
Kaiyu Li, Zepeng Xin, Li Pang, Chao Pang, Yupeng Deng, Jing Yao, Guisong Xia,
  Deyu Meng, Zhi Wang, and Xiangyong Cao.
\newblock {SegEarth}-{R1}: {Geospatial} {Pixel} {Reasoning} via {Large}
  {Language} {Model}, 2025.

\bibitem[Li et~al.(2026{\natexlab{a}})Li, Cao, Deng, Pang, Xin, Qiao, Gong,
  Meng, and Wang]{li_dynamicearth_2026}
Kaiyu Li, Xiangyong Cao, Yupeng Deng, Chao Pang, Zepeng Xin, Hui Qiao, Tieliang
  Gong, Deyu Meng, and Zhi Wang.
\newblock {DynamicEarth}: {How} {Far} are {We} from {Open}-{Vocabulary}
  {Change} {Detection}?
\newblock \emph{Proceedings of the AAAI Conference on Artificial Intelligence},
  40\penalty0 (8):\penalty0 6279--6287, 2026{\natexlab{a}}.

\bibitem[Li et~al.(2026{\natexlab{b}})Li, Li, Zhang, Fang, Lin, Wang, Wu, and
  Fan]{li_decoding_2026}
Xiaohe Li, Jiahao Li, Kaixin Zhang, Yuqiang Fang, Leilei Lin, Hong Wang, Haohua
  Wu, and Zide Fan.
\newblock Decoding the {Delta}: {Unifying} {Remote} {Sensing} {Change}
  {Detection} and {Understanding} with {Multimodal} {Large} {Language}
  {Models}, 2026{\natexlab{b}}.

\bibitem[Liu et~al.(2024)Liu, Chen, Zhang, Qi, Zou, and
  Shi]{liu_change-agent_2024}
Chenyang Liu, Keyan Chen, Haotian Zhang, Zipeng Qi, Zhengxia Zou, and Zhenwei
  Shi.
\newblock Change-{Agent}: {Toward} {Interactive} {Comprehensive} {Remote}
  {Sensing} {Change} {Interpretation} and {Analysis}.
\newblock \emph{IEEE Transactions on Geoscience and Remote Sensing},
  62:\penalty0 1--16, 2024.

\bibitem[Liu et~al.(2023)Liu, Li, Wu, and Lee]{liu_visual_2023}
Haotian Liu, Chunyuan Li, Qingyang Wu, and Yong~Jae Lee.
\newblock Visual {Instruction} {Tuning}.
\newblock In \emph{Advances in Neural Information Processing Systems}, pages
  34892--34916. Curran Associates, Inc., 2023.

\bibitem[Mei et~al.(2024)Mei, Ye, Xu, Wang, Wang, Lei, Yang, and
  Li]{mei_scd-sam_2024}
Liye Mei, Zhaoyi Ye, Chuan Xu, Hongzhu Wang, Ying Wang, Cheng Lei, Wei Yang,
  and Yansheng Li.
\newblock {SCD}-{SAM}: {Adapting} {Segment} {Anything} {Model} for {Semantic}
  {Change} {Detection} in {Remote} {Sensing} {Imagery}.
\newblock \emph{IEEE Transactions on Geoscience and Remote Sensing},
  62:\penalty0 1--13, 2024.

\bibitem[Ravi et~al.(2025)Ravi, Gabeur, Hu, Hu, Ryali, Ma, Khedr, R{\"a}dle,
  Rolland, Gustafson, Mintun, Pan, Alwala, Carion, Wu, Girshick, Doll{\'a}r,
  and Feichtenhofer]{ravi_sam_2025}
Nikhila Ravi, Valentin Gabeur, Yuan-Ting Hu, Ronghang Hu, Chaitanya Ryali,
  Tengyu Ma, Haitham Khedr, Roman R{\"a}dle, Chloe Rolland, Laura Gustafson,
  Eric Mintun, Junting Pan, Kalyan~Vasudev Alwala, Nicolas Carion, Chao-Yuan
  Wu, Ross Girshick, Piotr Doll{\'a}r, and Christoph Feichtenhofer.
\newblock {SAM} 2: {Segment} {Anything} in {Images} and {Videos}.
\newblock In \emph{International Conference on Learning Representations}, pages
  28085--28128, 2025.

\bibitem[Ren et~al.(2024)Ren, Huang, Wei, Zhao, Fu, Feng, and
  Jin]{ren_pixellm_2024}
Zhongwei Ren, Zhicheng Huang, Yunchao Wei, Yao Zhao, Dongmei Fu, Jiashi Feng,
  and Xiaojie Jin.
\newblock {PixelLM}: {Pixel} {Reasoning} with {Large} {Multimodal} {Model}.
\newblock In \emph{Proceedings of the IEEE/CVF Conference on Computer Vision
  and Pattern Recognition (CVPR)}, pages 26374--26383, 2024.

\bibitem[Tian et~al.(2020)Tian, Ma, Zheng, and Zhong]{tian_hi-ucd_2020}
Shiqi Tian, Ailong Ma, Zhuo Zheng, and Yanfei Zhong.
\newblock Hi-{UCD}: {A} {Large}-scale {Dataset} for {Urban} {Semantic} {Change}
  {Detection} in {Remote} {Sensing} {Imagery}, 2020.

\bibitem[Xia et~al.(2024)Xia, Han, Han, Pan, Song, and Huang]{xia_gsva_2024}
Zhuofan Xia, Dongchen Han, Yizeng Han, Xuran Pan, Shiji Song, and Gao Huang.
\newblock {GSVA}: {Generalized} {Segmentation} via {Multimodal} {Large}
  {Language} {Models}.
\newblock In \emph{Proceedings of the IEEE/CVF Conference on Computer Vision
  and Pattern Recognition (CVPR)}, pages 3858--3869, 2024.

\bibitem[Xin et~al.(2026)Xin, Li, Chen, Li, Xiao, Qiao, Zhang, Meng, and
  Cao]{xin_segearth-r2_2026}
Zepeng Xin, Kaiyu Li, Luodi Chen, Wanchen Li, Yuchen Xiao, Hui Qiao, Weizhan
  Zhang, Deyu Meng, and Xiangyong Cao.
\newblock {SegEarth}-{R2}: {Towards} {Comprehensive} {Language}-guided
  {Segmentation} for {Remote} {Sensing} {Images}.
\newblock In \emph{Proceedings of the IEEE/CVF Conference on Computer Vision
  and Pattern Recognition (CVPR)}, pages 13199--13210, 2026.

\bibitem[Yang et~al.(2022)Yang, Xia, Liu, Du, Yang, Pelillo, and
  Zhang]{yang_semantic_2021}
Kunping Yang, Gui-Song Xia, Zicheng Liu, Bo Du, Wen Yang, Marcello Pelillo, and
  Liangpei Zhang.
\newblock Asymmetric {Siamese} {Networks} for {Semantic} {Change} {Detection}
  in {Aerial} {Images}.
\newblock \emph{IEEE Transactions on Geoscience and Remote Sensing},
  60:\penalty0 1--18, 2022.

\bibitem[Yang et~al.(2023)Yang, Qu, Lai, Tian, Peng, Liu, and
  Jia]{yang_lisa_2023}
Senqiao Yang, Tianyuan Qu, Xin Lai, Zhuotao Tian, Bohao Peng, Shu Liu, and
  Jiaya Jia.
\newblock {LISA}++: {An} {Improved} {Baseline} for {Reasoning} {Segmentation}
  with {Large} {Language} {Model}, 2023.

\bibitem[Zhang et~al.(2026{\natexlab{a}})Zhang, Li, Dong, Wu, Yu, Wang, Li, and
  Li]{zhang_unichange_2026}
Xu Zhang, Danyang Li, Xiaohang Dong, Tianhao Wu, Hualong Yu, Jianye Wang,
  Qicheng Li, and Xiang Li.
\newblock {UniChange}: {Unifying} {Change} {Detection} with {Multimodal}
  {Large} {Language} {Model}.
\newblock In \emph{Proceedings of the IEEE/CVF Conference on Computer Vision
  and Pattern Recognition (CVPR)}, pages 42169--42179, 2026{\natexlab{a}}.

\bibitem[Zhang et~al.(2026{\natexlab{b}})Zhang, Li, Xia, Dong, Yu, Wang, and
  Li]{zhang_omniovcd_2026}
Xu Zhang, Danyang Li, Yingjie Xia, Xiaohang Dong, Hualong Yu, Jianye Wang, and
  Qicheng Li.
\newblock {OmniOVCD}: {Streamlining} {Open}-{Vocabulary} {Change} {Detection}
  with {SAM} 3, 2026{\natexlab{b}}.

\end{thebibliography}
}
\end{document}